\documentclass[10pt,twocolumn,letterpaper]{article}
\ifdefined\pdfminorversion\pdfminorversion=7\fi
\usepackage[pagenumbers]{cvpr}
\usepackage{mathtools}
\usepackage{xurl}
\definecolor{cvprblue}{rgb}{0.21,0.49,0.74}
\usepackage[pagebackref,breaklinks,colorlinks,allcolors=cvprblue]{hyperref}
\usepackage[capitalize]{cleveref}

\def\confName{CVPR}
\def\confYear{2027}
\title{PhiDrive: Learning to Drive with Physics-Inspired Risk Potentials}
\author{Yilong Qiu$^{1}$, Jianhao Pan$^{2}$, Wangkun$^{1}$, Mo$^{3}$, Yifan Wang$^{4}$, Shuo Bao$^{5}$, Yan Liben$^{6}$, Xinzhou Wang$^{3}$, Fuchun Sun$^{3}$\\[2pt]
{\small $^{1}$Beijing Institute of Technology \quad $^{2}$Beijing Normal-Hong Kong Baptist University \quad $^{3}$Tsinghua University}\\
{\small $^{4}$Harbin Institute of Technology \quad $^{5}$Peking University \quad $^{6}$Air Force Medical Center}}
\usepackage{stfloats}
\begin{document}
\maketitle
\vspace{-10pt}
\begin{abstract}
End-to-end autonomous driving has made substantial progress in routine scenarios, yet reliable decision-making in challenging long-tail scenarios remains difficult. Addressing this challenge requires policies to understand how surrounding traffic participants constrain ego motion across space and time. Inspired by the relationships among sources, potentials, and gradients in physical fields, we propose PhiDrive, a vision-language-action framework that learns traffic risk potentials before learning driving actions. Each traffic participant is modeled as a moving source of an anisotropic scalar potential, whose orientation, spatial extent, and strength are determined by its state and geometry. Temporal propagation and multi-source superposition combine these local contributions into a shared risk potential landscape. Potential values describe the spatial distribution of traffic influence, while negative gradients indicate directions of local potential decrease. To incorporate this structure into driving representations, we jointly supervise the adaptation of pretrained visual memory using potential values, spatial derivatives, and source attributes before trajectory learning. A conditional flow expert then integrates the adapted visual memory with explicit field memory to learn driving from expert trajectories, followed by Risk-GRPO policy refinement using driving rewards. PhiDrive achieves 92.84 PDMS with NAVSIM v1 evaluation and 86.29 EPDMS using v2 metrics. Stratified analysis further shows pronounced gains on difficult scenes: on 1,298 baseline-defined difficult scenes, mean PDMS improves by 86.2\% before reward refinement. Risk potentials thus provide a unified, physics-inspired representation connecting traffic geometry, visual representation learning, and driving behavior.
\end{abstract}
\vspace{-6pt}
\begin{figure*}[t]
\centering
\includegraphics[width=\linewidth]{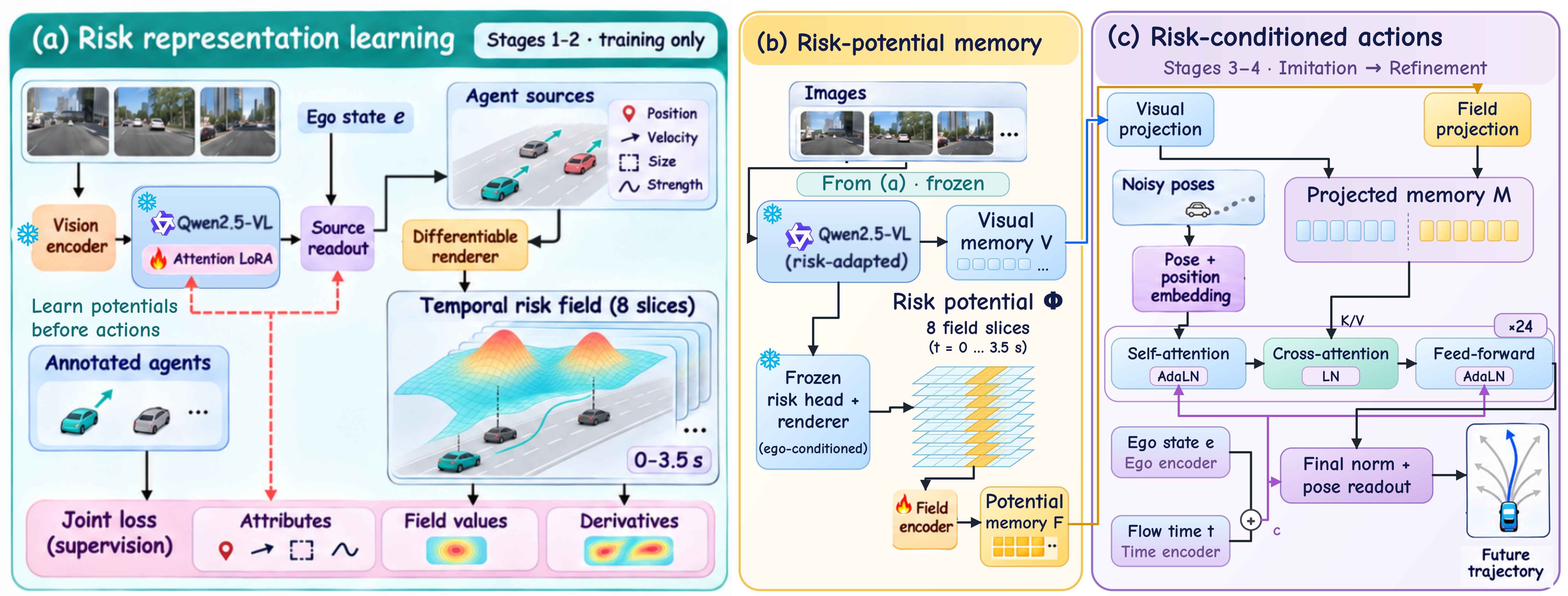}
\caption{PhiDrive learns risk potentials before driving actions. (a) Participant-derived spatial supervision adapts visual memory in Stages~1--2. (b) The adapted backbone and risk head are reused and frozen, providing visual memory and temporal risk-potential memory. (c) Both memories condition a flow expert trained by trajectory imitation in Stage~3 and Risk-GRPO refinement in Stage~4. The field encoder is trained in Stage~3 and frozen in Stage~4.}
\label{fig:1}
\end{figure*}

\section{Introduction}
End-to-end autonomous driving has advanced in routine scenarios, yet reliable decisions under complex interactions and in long-tail situations remain difficult~\cite{r30,r31}. Driving requires understanding how surrounding traffic constrains future ego motion. At similar distances, a vehicle crossing the ego path and one moving away can require different responses. Position, motion, and geometry jointly determine these constraints, which evolve over time. Learning their spatial structure could help a driving policy interpret interactions before selecting an action.

Structured driving methods organize scenes through participant states and geometric relationships~\cite{r1,r2}, while vision-language-action frameworks connect pretrained knowledge with generative action experts~\cite{r3,r4}. Expert trajectories supervise behavioral choices, but participant annotations also contain information about the surrounding traffic. Turning those annotations into spatial targets offers supervision beyond the demonstrated trajectory. Our question is how this structure can adapt pretrained visual memory to represent traffic influence across space and time before action imitation.

\begin{figure*}[t]
\centering
\includegraphics[width=0.94\linewidth]{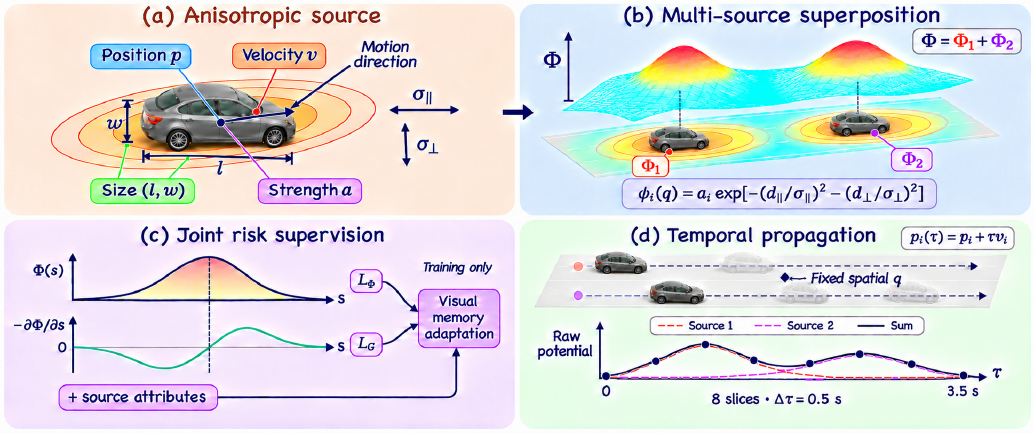}
\caption{Construction and supervision of risk potentials. (a) Position, velocity, size, and strength define an anisotropic source with longitudinal and lateral scales. (b) At a given time slice, source kernels add pointwise to form the composite potential. (c) Ground-truth value and negative-derivative profiles define spatial targets alongside source attributes. The auxiliary difference loss uses the signs and scales specified in Sec.~3.3. (d) Constant-velocity propagation produces eight slices over 0--3.5 seconds at 0.5-second intervals; curves show individual and summed raw potentials at a fixed query $q$. All panels are schematic. Derivatives supervise representation rather than directly control the vehicle.}
\label{fig:2}
\end{figure*}

Physical potential fields provide a starting point. Sources, scalar potentials, and gradients have explicit relationships in physical descriptions such as electric and gravitational fields. Inspired by these relationships, we model traffic participants as moving sources of anisotropic potentials: motion determines orientation and propagation, while speed and geometry shape extent and strength. Superposition combines their contributions in a shared temporal landscape. Potential values $\Phi$ describe combined influence, and negative gradients $-\nabla\Phi$ describe directions of local potential decrease. This connects source states, spatial distributions, and local variation through a common representation (\cref{fig:2}).

Potential fields have been used in obstacle avoidance, driving-risk modeling, and planning~\cite{r5,r6,r7,r32}. Our contribution is to turn participant annotations into dense supervision for pretrained visual memory before trajectory learning. PhiDrive learns risk potentials before driving actions (\cref{fig:1}). A risk head reads participant attributes from visual memory, and a differentiable renderer turns them into temporal potentials. Field-value and attribute losses train the head and language-attention adapters, with an auxiliary spatial-difference term. The adapted memory and explicit field memory then condition a flow action expert, trained first by trajectory imitation and subsequently by Risk-GRPO with driving rewards. The adapted backbone and risk head remain frozen while the action expert learns to use their outputs.

Each annotated participant provides supervision across the surrounding grid and future time slices. Rendering links these dense targets to source predictions and visual-memory adapters, while attribute losses retain the connection to identifiable participants. The action expert learns how to combine this spatial structure with the broader visual context.

PhiDrive achieves 92.84 PDMS with NAVSIM v1 evaluation and 86.29 EPDMS using v2 metrics. Improvements are particularly pronounced on difficult scenes: mean PDMS increases by 86.2\% on 1,298 fixed baseline-defined difficult scenes before reward refinement. Risk-GRPO then improves the risk-conditioned policy with driving rewards, linking learned spatial risk structure to action generation and policy refinement.

Our contributions are:
\begin{itemize}
\item \textbf{A compositional temporal risk-potential model.} Participant-centered sources, temporal propagation, and superposition connect traffic states to spatial influence and local variation.
\item \textbf{Potential-structured visual-memory adaptation.} Dense rendered fields and participant attributes adapt the risk readout and pretrained visual memory before trajectory imitation.
\item \textbf{Risk-conditioned group-relative policy refinement.} We introduce Risk-GRPO to refine the flow expert under frozen risk-adapted visual and field memories using group-relative driving rewards, connecting spatial risk learning, trajectory imitation, and reward-based policy improvement.
\end{itemize}

\section{Related Work}

\paragraph{Risk fields and scene representations.}
Artificial potential fields model obstacle influence~\cite{r5}, and the Driver's Risk Field links spatial risk to behavior~\cite{r6}. FlowDrive learns BEV field features for anchor refinement and diffusion planning~\cite{r7}. READ learns continuous risk fields jointly with planning from partial geometric and behavioral constraints~\cite{r32}. PhiDrive instead renders dense analytic targets from participant annotations, fits the source readout and visual-memory adapters before action learning, and freezes this representation for flow planning. UniAD/VAD use entity queries/vectors~\cite{r1,r2}, TransFuser fuses cameras and LiDAR~\cite{r16}, and Hydra-MDP distills candidate quality~\cite{r17}.

\paragraph{Pretrained models and generative driving.}
LMDrive and DriveLM use instructions and driving questions~\cite{r13,r14}. ReCogDrive adapts VLMs through driving QA~\cite{r3}; Qwen-Drive connects pretrained memory to a flow expert~\cite{r4}. WoTE predicts trajectory-conditioned BEV features~\cite{r15}, while SimWAM jointly learns video and actions~\cite{r12}. DiffusionDrive generates actions through truncated diffusion~\cite{r18}; flow matching and diffusion Transformers provide continuous objectives and conditional architectures~\cite{r10,r19}, and $\pi_0$ couples a VLM with a flow expert~\cite{r20}. ReCogDrive, DiffusionDriveV2, Qwen-Drive, and SimWAM apply group-relative driving rewards~\cite{r3,r4,r12,r21}. PhiDrive conditions flow imitation on risk-adapted visual and temporal field memories and refines its policy with Risk-GRPO, built on Flow-GRPO~\cite{r11}.

\section{Method}
\subsection{Overview}
PhiDrive takes front, front-left, and front-right images and an ego feature vector $e\in\mathbb R^8$, predicting eight poses $(x,y,\psi)$ at 0.5-second intervals over four seconds (\cref{fig:1}). A Qwen2.5-VL-3B backbone~\cite{r8} supplies visual memory $M_v\in\mathbb R^{S\times2048}$. The risk head predicts source attributes from this memory. A differentiable renderer then converts them into temporal potentials $\widehat\Phi\in\mathbb R^{8\times100\times100}$. A field encoder converts them into spatially indexed memory $M_f$ for a conditional flow expert.

\begin{figure*}[t]
\centering
\includegraphics[width=0.96\linewidth]{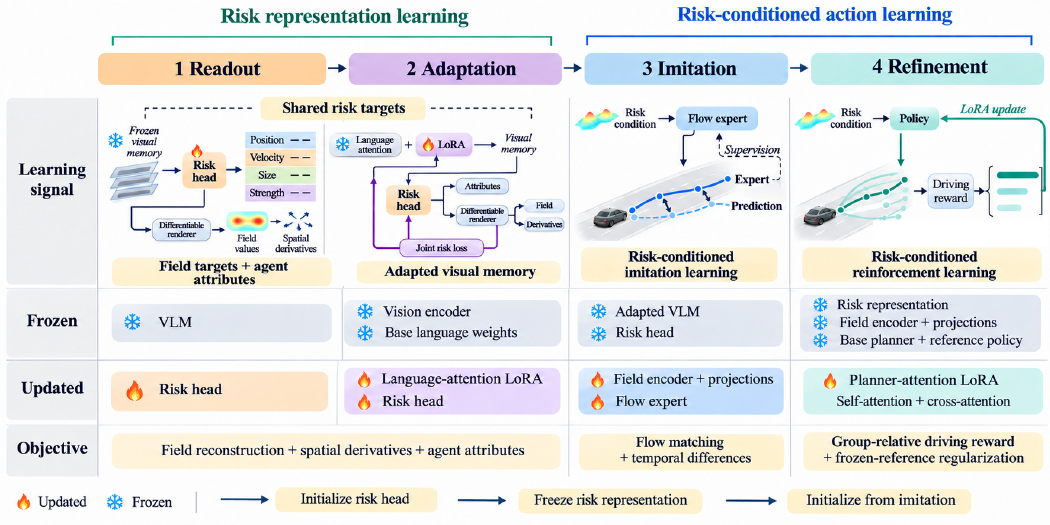}
\caption{Four-stage training: source readout from frozen memory, joint risk-supervised adaptation, memory-conditioned imitation, and Risk-GRPO driving-reward refinement. Stages~1--2 train the risk head and visual-memory adapters; Stages~3--4 freeze these modules. Updated modules are specified in Sec.~3. Feature and field patterns are schematic.}
\label{fig:3}
\end{figure*}

We train PhiDrive in four stages: source readout, joint adaptation of the readout and visual memory, trajectory imitation, and Risk-GRPO policy refinement (\cref{fig:3}). Stages~1--2 learn the risk representation; Stage~3 learns to generate trajectories from visual and field memories; Stage~4 refines their use through driving rewards.

\subsection{Temporal Anisotropic Risk-Potential Targets}
We place a moving potential source at each traffic participant. Position anchors each source; motion, size, and strength set its orientation, extent, and amplitude (\cref{fig:2}a). For participant $i$, let $p_i,v_i,\ell_i,w_i$ denote position, velocity, length, and width in the input-time ego frame. Constant-velocity propagation gives $p_i^k=p_i+\tau_kv_i$, where $\tau_k=0.5k$, $k=0,\ldots,7$ (\cref{fig:2}d). All slices share this fixed frame. Field times span 0--3.5 seconds; future action labels span 0.5--4 seconds.

For speed $s_i=\lVert v_i\rVert>0.5\,\mathrm{m/s}$, longitudinal unit vector $h_i$ follows velocity; slower-source targets use annotated body heading. With perpendicular unit vector $h_i^\perp=(-h_{i,y},h_{i,x})$, displacements at grid point $q=(x,y)$ are
\begin{equation}
\begin{aligned}
d_{i,\parallel}^{k}=h_i^{\mathsf T}(q-p_i^k),\\
d_{i,\perp}^{k}=(h_i^\perp)^{\mathsf T}(q-p_i^k).
\label{eq:1}
\end{aligned}
\end{equation}

Longitudinal and lateral influence scales depend on speed and geometry:
\begin{samepage}
\begin{equation}
\sigma_{i,\parallel}=0.5+0.25s_i+0.15\ell_i,
\label{eq:2}
\end{equation}

\begin{equation}
\sigma_{i,\perp}=\max(0.3,\,0.2w_i+0.05s_i).
\label{eq:3}
\end{equation}

\end{samepage}
Each kernel is symmetric about its propagated center. Pointwise superposition combines the source kernels (\cref{fig:2}b):
\begin{equation}
\begin{aligned}
\widetilde\Phi_k(q)={} &e^{-0.1k}\sum_i a_i^k
\exp\!\left[
-\frac{(d_{i,\parallel}^{k})^2}{\sigma_{i,\parallel}^{2}}
-\frac{(d_{i,\perp}^{k})^2}{\sigma_{i,\perp}^{2}}
\right].
\label{eq:4}
\end{aligned}
\end{equation}

Amplitude $a_i^k$ combines size, speed, and direction relative to the ego vehicle; the direction term uses annotated ego trajectories to construct training targets (details in a later version). Inference renders fields from predicted sources. The exponential describes spatial decay, and $e^{-0.1k}$ attenuates later slices.

Potential values describe combined influence; $-\nabla_q\widetilde\Phi_k(q)$ describes local potential decrease. Summed fields on the $100\times100$ grid are temporally smoothed and scene-maximum normalized to $\Phi^*$. Target differences are $G^*=-D\Phi^*$, where $D=(D_x,D_y)$ uses centered grid-index differences and one-sided boundary differences. These dimensionless potentials encode relative traffic influence; $D$ is measured per grid index.

\subsection{Risk-Supervised Visual-Memory Adaptation}
The risk head reads $M_v$ and $e$ through 32 anchored queries in an $8\times4$ layout, predicting position offsets, velocity, size, and sigmoid strength. Offsets are $30\tanh(\Delta p)$ meters per coordinate; sizes are positive with a 0.5-meter minimum. Differentiable propagation and superposition use the target speed/size width formulas and temporal smoothing, allowing dense field losses to train source readout. Predicted strengths are learned. Unlike scene-normalized targets, predicted fields retain raw amplitudes and velocity-defined orientations (details in a later version).

Field values and source attributes train the risk representation, together with an auxiliary spatial-difference term (\cref{fig:2}c):
\begin{equation}
\begin{aligned}
\mathcal L_{\mathrm{risk}}
={} &\mathcal L_{\Phi}+0.5\mathcal L_G\\ &
+\sum_{b\in\{p,v,\mathrm{size},\mathrm{intensity}\}}
\lambda_b\mathcal L_b.
\label{eq:5}
\end{aligned}
\end{equation}

Here $\mathcal L_\Phi=\operatorname{MSE}(\widehat\Phi,\Phi^*)$ and $\mathcal L_G=\operatorname{MSE}(D\widehat\Phi,-D\Phi^*)$. Field losses aggregate over space and time, and attribute losses anchor position, velocity, size, and strength (details in a later version). In Stage~2, gradients reach LoRA through the risk head. Only scalar fields feed $M_f$.

Stage~1 freezes the VLM and trains the risk head. Stage~2 initializes from this head and jointly updates it with rank-16, scale-32 LoRA~\cite{r9} in language-attention projections, keeping the vision encoder and base language weights frozen. Both stages use NAVSIM and OpenScene participant annotations; the resulting backbone and head remain frozen in Stages~3--4.

\subsection{Field-Memory-Conditioned Flow Imitation}
The field encoder treats eight slices as channels and forms nonoverlapping $10\times10$ spatial patches. Each patch retains the temporal profile of combined source potentials at a fixed spatial location. Tokens receive learned $100\times256$ positional embeddings, pass through two width-256 Transformer layers, and project to $M_f\in\mathbb R^{100\times512}$. We project the visual and field memories into the same planning space, add modality embeddings, and concatenate their tokens:
\begin{equation}
M=[P_v(M_v)+m_v;\ P_f(M_f)+m_f].
\label{eq:6}
\end{equation}

$P_v$ uses LayerNorm and a $2048\rightarrow1024$ projection; $P_f$ projects $512\rightarrow1024$. The semicolon concatenates sequences. The width-1024, 24-block expert uses eight trajectory tokens, self-attention across poses, cross-attention to $M$, and flow-time/ego-state adaptive layer normalization~\cite{r19}.

Stage~3 trains the field encoder, projections, and expert on NAVSIM trajectories. Poses are normalized by $(32\,\mathrm m,32\,\mathrm m,\pi\,\mathrm{rad})$. For expert trajectory $z_1$ and Gaussian noise $z_0$, flow matching~\cite{r10} samples
\begin{equation}
\begin{aligned}
z_t=(1-t)z_0+tz_1,\\ z_0\sim\mathcal N(0,I),
t=\min(\widetilde t,0.9),\quad
\widetilde t\sim\mathrm{Beta}(1.5,1).
\label{eq:7}
\end{aligned}
\end{equation}

Flow time $t$ differs from physical propagation time $\tau_k$. Predicting the clean endpoint $\widehat z_1=f_\theta(z_t,t,M,e)$ induces
\begin{equation}
u_\theta(z_t,t)
=\frac{\widehat z_1-z_t}{\max(1-t,0.1)}.
\label{eq:8}
\end{equation}

Trajectory supervision is combined with temporal regularization:
\begin{equation}
\mathcal L_{\mathrm{IL}}
=\ell_{\mathrm{traj}}(\theta;z_0,z_1,t,M,e)
+\eta_1\mathcal R_1+\eta_2\mathcal R_2.
\label{eq:9}
\end{equation}

Here $\ell_{\mathrm{traj}}$ is squared velocity error against $z_1-z_0$, equivalently squared endpoint error weighted by $(1-t)^{-2}\leq100$. The terms $\mathcal R_1$ and $\mathcal R_2$ match the predicted and demonstrated first- and second-order pose differences using smooth-$L_1$ losses, weighted by $\eta_1=2\times10^{-4}$ and $\eta_2=2\times10^{-5}$. Inference uses ten uniform Euler updates from Gaussian noise, then restores physical coordinates (details in a later version).

\subsection{Risk-GRPO: Risk-Conditioned Policy Refinement}
Risk-GRPO refines $\pi_\theta(z\mid M_v,M_f,e)$ using risk-adapted visual memory $M_v$ and temporal potential memory $M_f$. These memories carry the risk representation learned in Stages~1--2 through imitation and reward refinement.

Stage~4 initializes trainable and frozen reference policies from Stage~3. For each training scene $s$, $G=8$ sampled trajectories share the same visual and field memories. Driving feedback combines no collision (NC), drivable-area compliance (DAC), ego progress (EP), time-to-collision compliance (TTC), and comfort (C)~\cite{r22}:
\begin{equation}
R_w(z;s)
=\mathrm{NC}\cdot\mathrm{DAC}\cdot
\frac{w\,\mathrm{EP}+5\,\mathrm{TTC}+2\,\mathrm C}{w+7}.
\label{eq:10}
\end{equation}

Training uses $w=10$; standard evaluation uses $w=5$. Following Flow-GRPO~\cite{r11}, rewards are centered by the same-scene group mean and normalized by the cross-worker batch standard deviation; equal-reward groups give zero policy-update advantages. A clipped group-relative objective and a transition-mean constraint to the frozen reference limit policy shifts (details in a later version).

Risk-GRPO updates rank-16, scale-32 LoRA in planner self- and cross-attention, connecting trajectory tokens to visual and field context. The backbone, risk head, field encoder, projections, base planner, and reference policy remain frozen. Updates refine the policy's use of fixed risk memory~\cite{r12}, focusing on low-scoring imitation scenes (Sec.~4.1).

\section{Experiments}\label{sec:experiments}
We evaluate PhiDrive on NAVSIM v1 and v2 through benchmark comparisons, potential-memory ablations, and fixed-cohort difficult-scene analyses. Reconstruction and fixed-candidate ranking experiments examine the learned spatial representation and its relationship to trajectory quality. Qualitative driving results visualize the resulting behavior.
\subsection{Implementation Details}
\paragraph{Risk learning and action training.}
PhiDrive couples Qwen2.5-VL-3B~\cite{r8} with a conditional flow expert through four-stage training (\cref{fig:3}). Risk representation learning uses approximately 671K NAVSIM \texttt{navtrain} and OpenScene samples. We first learn participant-source readout on frozen visual memory, then adapt the head and backbone attention through LoRA using potential values, spatial differences, and source attributes, two epochs per stage. Trajectory imitation trains the field encoder and expert on 85,109 \texttt{navtrain} scenes, conditioning actions on risk-adapted visual memory and temporal potential memory. Finally, Risk-GRPO updates planner attention on low-scoring training scenes with risk memory fixed. Training uses NVIDIA A800 GPUs; settings will be provided in a later version.
\paragraph{Dataset and metrics.}
NAVSIM~\cite{r22} is a planning-oriented benchmark built on OpenScene, using non-reactive simulation against recorded traffic. PhiDrive uses three front-facing cameras and ego state. We evaluate 12,146 \texttt{navtest} scenes with v1 PDMS and v2 EPDMS~\cite{r33}. PDMS aggregates NC, DAC, TTC, EP, and comfort; EPDMS adds direction/traffic-light compliance, lane keeping, and temporal comfort. Scores use a 0--100 scale; details will be provided in a later version.

\subsection{Benchmark Comparison}
Table~\ref{tab:combined} reports the NAVSIM comparisons. PhiDrive achieves 92.84 PDMS on v1 and 86.29 EPDMS with v2 metrics. Under the same v1 protocol, Risk-GRPO improves risk SFT from 92.18 to 92.84, with gains in all five subscores. Single-sample and selection-exclusion analyses will be provided in a later version.
\begin{table*}[t]
\centering\footnotesize
\setlength{\tabcolsep}{2.4pt}
\renewcommand{\arraystretch}{0.90}
\caption{Performance comparison on NAVSIM \texttt{navtest} using closed-loop planning metrics. C denotes camera and L LiDAR. All metrics use a 0--100 scale; higher is better.}
\label{tab:combined}
\begin{subtable}[t]{\linewidth}
\centering
\caption{NAVSIM v1}\label{tab:1}
\begin{tabular*}{\linewidth}{@{}l@{\extracolsep{\fill}}rrrrrrr@{}}\toprule
Method & Input & NC & DAC & EP & TTC & C & PDMS \\\midrule
UniAD~\cite{r1} & 6$\times$C & 97.8 & 91.9 & 78.8 & 92.9 & \textbf{100.0} & 83.4 \\
TransFuser~\cite{r16} & 3$\times$C+L & 97.7 & 92.8 & 79.2 & 92.8 & \textbf{100.0} & 84.0 \\
DiffusionDrive~\cite{r18} & 3$\times$C+L & 98.2 & 96.2 & 82.2 & 94.7 & \textbf{100.0} & 88.1 \\
WoTE~\cite{r15} & 3$\times$C+L & 98.5 & 96.8 & 81.9 & 94.9 & 99.9 & 88.3 \\
SeerDrive~\cite{r23} & 3$\times$C+L & 98.4 & 97.0 & 83.2 & 94.9 & 99.9 & 88.9 \\
AutoVLA~\cite{r24} & 3$\times$C & 98.4 & 95.6 & 81.9 & \textbf{98.0} & 99.9 & 89.1 \\
ReCogDrive~\cite{r3} & 1$\times$C & 97.9 & 97.3 & 87.3 & 94.9 & \textbf{100.0} & 90.8 \\
ExploreVLA~\cite{r25} & 1$\times$C & \textbf{98.8} & 98.4 & 83.5 & 96.5 & 99.9 & 90.4 \\
SGDrive~\cite{r26} & 1$\times$C & 98.6 & 97.8 & 85.8 & 96.2 & \textbf{100.0} & 91.1 \\
Epona~\cite{r27} & 1$\times$C & 97.9 & 95.1 & 80.4 & 93.8 & 99.9 & 86.2 \\
DriveWAM~\cite{r28} & 1$\times$C & 98.3 & 98.1 & 84.3 & 95.2 & \textbf{100.0} & 90.1 \\
SimWAM~\cite{r12} & 1$\times$C & 98.4 & \textbf{98.7} & 86.4 & 95.5 & \textbf{100.0} & 91.5 \\
Qwen-Drive-1.0-RL~\cite{r4} & 3$\times$C & 98.6 & 98.2 & 84.8 & 95.9 & \textbf{100.0} & 90.7 \\
\midrule
PhiDrive (SFT) & 3$\times$C & 98.38 & 96.06 & 92.03 & 95.03 & 99.97 & 92.18 \\
PhiDrive (+ Risk-GRPO) & 3$\times$C & 98.52 & 96.45 & \textbf{92.4} & 95.7 & 99.98 & \textbf{92.84} \\
\bottomrule\end{tabular*}
\end{subtable}
\par\vspace{3pt}
\begin{subtable}[t]{\linewidth}
\centering
\caption{NAVSIM v2}\label{tab:2}
\begin{tabular*}{\linewidth}{@{}l@{\extracolsep{\fill}}rrrrrrrrrr@{}}\toprule
Method & NC & DAC & DDC & TLC & EP & TTC & LK & C/HC & EC & EPDMS \\\midrule
Ego Status MLP~\cite{r34} & 93.1 & 77.9 & 92.7 & 99.6 & 86.0 & 91.5 & 89.4 & 98.3 & 85.4 & 64.0 \\
TransFuser~\cite{r34} & 96.9 & 89.9 & 97.8 & 99.7 & 87.1 & 95.4 & 92.7 & 98.3 & 87.2 & 76.7 \\
Hydra-MDP++~\cite{r34} & 97.2 & 97.5 & 99.4 & 99.6 & 83.1 & 96.5 & 94.4 & 98.2 & 70.9 & 81.4 \\
DriveSuprim~\cite{r34} & 97.5 & 96.5 & 99.4 & 99.6 & 88.4 & 96.6 & 95.5 & 98.3 & 77.0 & 83.1 \\
Hydra-MDP~\cite{r38} & 97.5 & 96.3 & 98.3 & \textbf{99.9} & 80.1 & 93.0 & 65.5 & \textbf{100} & \textbf{97.4} & 79.8 \\
DiffusionDrive~\cite{r34} & 98.2 & 95.9 & 99.4 & 99.8 & 87.5 & 97.3 & 96.8 & 98.3 & 87.7 & 84.5 \\
ResAD~\cite{r34} & 97.8 & 97.2 & \textbf{99.5} & 99.8 & 88.2 & 96.9 & 97.0 & 98.4 & 88.2 & 85.5 \\
VADv2~\cite{r38} & 97.3 & 91.7 & 98.2 & \textbf{99.9} & 77.6 & 92.7 & 66.0 & \textbf{100} & \textbf{97.4} & 76.6 \\
ReCogDrive~\cite{r3} & 98.3 & 95.2 & \textbf{99.5} & 99.8 & 87.1 & 97.5 & 96.6 & 98.3 & 86.5 & 83.6 \\
DiffusionDriveV2~\cite{r21} & 97.7 & 96.6 & 99.2 & 99.8 & 88.9 & 97.2 & 96.0 & 97.8 & 91.0 & 85.5 \\
DriveVLA-W0~\cite{r35} & 98.5 & \textbf{99.1} & 98.0 & 99.7 & 86.4 & 98.1 & 93.2 & 97.9 & 58.9 & 86.1 \\
SGDrive-2B (SFT)~\cite{r26} & \textbf{98.6} & 94.3 & \textbf{99.5} & \textbf{99.9} & 86.0 & 97.9 & 96.1 & 98.3 & 85.9 & 86.2 \\
WAM-Flow~\cite{r36} & 98.5 & 94.5 & \textbf{99.5} & 99.8 & 86.9 & 96.8 & \textbf{97.4} & 97.6 & 73.9 & 84.7 \\
HybridDriveVLA (Ang et al.)~\cite{r37} & \textbf{98.6} & 92.2 & 99.3 & 99.8 & 89.7 & \textbf{98.5} & 96.6 & 98.3 & 87.0 & 85.5 \\
\midrule
PhiDrive & 97.88 & 96.50 & 98.18 & 99.65 & \textbf{91.05} & 97.75 & 92.33 & 98.10 & 72.22 & \textbf{86.29} \\
\bottomrule\end{tabular*}
\end{subtable}
\par\smallskip
\begin{minipage}{\linewidth}\footnotesize
Evaluation settings and source-specific protocols will be provided in a later version, together with a discussion of checkpoint selection.
\end{minipage}
\end{table*}

\subsection{Potential-Memory Ablation}
To test whether potentials contribute beyond actor attributes, we compare two experts with the same frozen visual memory and 32 predicted sources. Both receive position, velocity, size, and strength. One directly encodes these attributes; the other renders temporal potentials that express their combined spatial influence. Both provide 100 tokens with nearly equal encoder capacity and share planner initialization, training data, and budget. Fixed final checkpoints use identical candidate seeds, without RL (details in a later version).
\begin{table*}[t]
\centering\footnotesize
\setlength{\tabcolsep}{2pt}
\caption{Risk-conditioning configurations and matched memory-representation controls. Penalty and low-progress incidences are percentages; PDMS uses a 0--100 scale.}
\label{tab:3}
\begin{subtable}[t]{0.60\linewidth}
\centering\caption{All 12,146 scenes}
\begin{tabular*}{\linewidth}{@{}l@{\extracolsep{\fill}}rrrrr@{}}
\toprule
Configuration & PDMS$\uparrow$ & NC pen.$\downarrow$ & TTC pen.$\downarrow$ & Low EP$\downarrow$ & p10$\uparrow$ \\
\midrule
No-risk SFT & 89.44 & 5.36 & 14.61 & 6.67 & 66.78 \\
\textbf{Risk SFT} & \textbf{92.18} & \textbf{2.50} & \textbf{7.06} & \textbf{5.52} & \textbf{83.07} \\
\textbf{Risk-GRPO} & \textbf{92.84} & \textbf{2.39} & \textbf{6.27} & \textbf{4.94} & \textbf{87.20} \\
\midrule
\multicolumn{6}{c}{Matched memory-representation controls}\\
Source attributes & 89.02 & 5.34 & 14.38 & 6.87 & 65.03 \\
\textbf{Potential field} & \textbf{90.16} & \textbf{4.31} & \textbf{12.46} & \textbf{6.13} & \textbf{70.57} \\
\bottomrule
\end{tabular*}
\end{subtable}\hfill
\begin{subtable}[t]{0.37\linewidth}
\centering\caption{Fixed difficult cohorts}
\begin{tabular*}{\linewidth}{@{}l@{\extracolsep{\fill}}rr@{}}
\toprule
Configuration & PDMS & Increment \\
\midrule
\multicolumn{3}{c}{Historical cohort: 1,298 scenes}\\
No-risk SFT & 33.16 & --- \\
\textbf{Risk SFT} & \textbf{61.74} & \textbf{+28.58} \\
\textbf{Risk-GRPO} & \textbf{64.73} & \textbf{+2.98} \\
\midrule
\multicolumn{3}{c}{Pre-existing cohort: 1,319 scenes}\\
Source attributes & 53.02 & --- \\
\textbf{Potential field} & \textbf{57.32} & \textbf{+4.31} \\
\bottomrule
\end{tabular*}
\end{subtable}
\par\smallskip\begin{minipage}{\linewidth}\footnotesize
NC/TTC penalty incidence: scenes with a sampled candidate scoring below 1. Low EP: mean candidate EP $<0.5$; p10: 10th-percentile scene PDMS. Historical configurations: see a later version. Matched arms share visual memory, source predictions, planner initialization and 53,175 updates, with no RL. Cohorts fix no-risk SFT PDMS $<70$ (1,298) or the previous matched base PDMS $<70$ (1,319). Increments use unrounded means; protocols and intervals will be provided in a later version.
\end{minipage}
\end{table*}

\begin{figure*}[t]
\centering
\begin{minipage}[c]{0.65\linewidth}
\includegraphics[width=\linewidth]{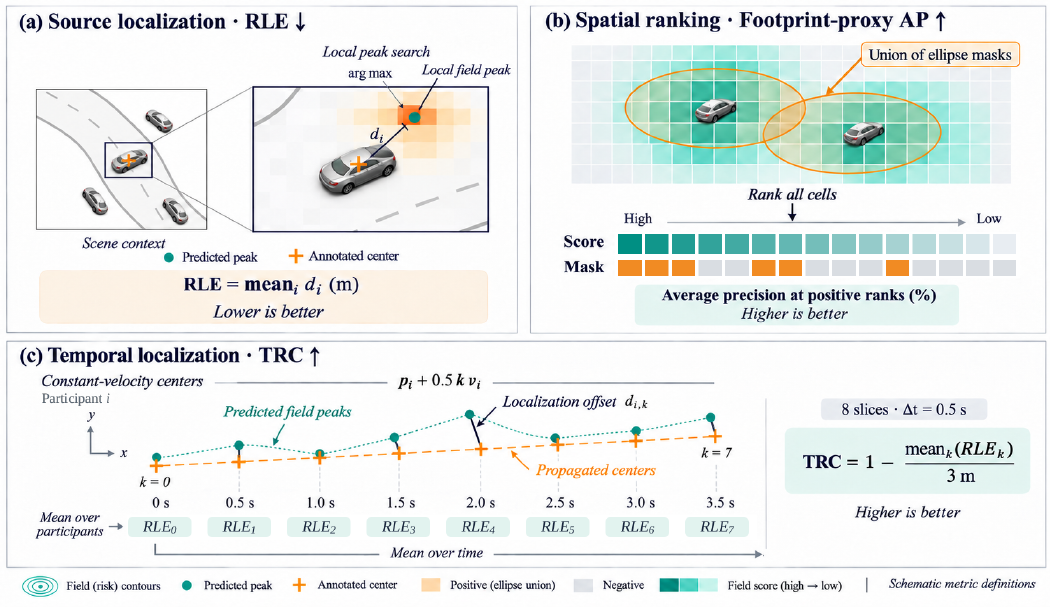}
\end{minipage}\hfill
\begin{minipage}[c]{0.33\linewidth}
\centering
\footnotesize
\setlength{\tabcolsep}{2pt}
\captionof{table}{Stage~1 and jointly adapted Stage~2 readouts. Each metric uses the same valid scenes in both stages. MSE is displayed multiplied by 1000.}
\label{tab:4}
\begin{tabular*}{\linewidth}{@{}l@{\extracolsep{\fill}}rrr@{}}\toprule
Metric & S1 & S2 & Scenes \\\midrule
RLE (m) & 2.475 & 2.277 & 11,353 \\
AP (\%) & 14.74 & 19.3 & 11,231 \\
MSE ($\times10^3$) & 2.293 & 2.123 & 12,146 \\
Cosine & 0.119 & 0.159 & 12,146 \\
TRC & 0.112 & 0.15 & 12,146 \\
\bottomrule\end{tabular*}

\end{minipage}
\caption{Risk-readout metrics. (a) At $k=0$, local search finds a predicted peak near each annotated center; RLE averages their planar distance. (b) Footprint-proxy AP ranks grid values against ellipse-union masks. (c) TRC repeats localization at propagated centers on a 3-meter scale. These schematic fields are relative risk proxies. Filtering and aggregation will be provided in a later version.}
\label{fig:4}
\end{figure*}

\begin{figure*}[t]
\centering
\begin{minipage}[c]{0.63\linewidth}
\includegraphics[width=\linewidth]{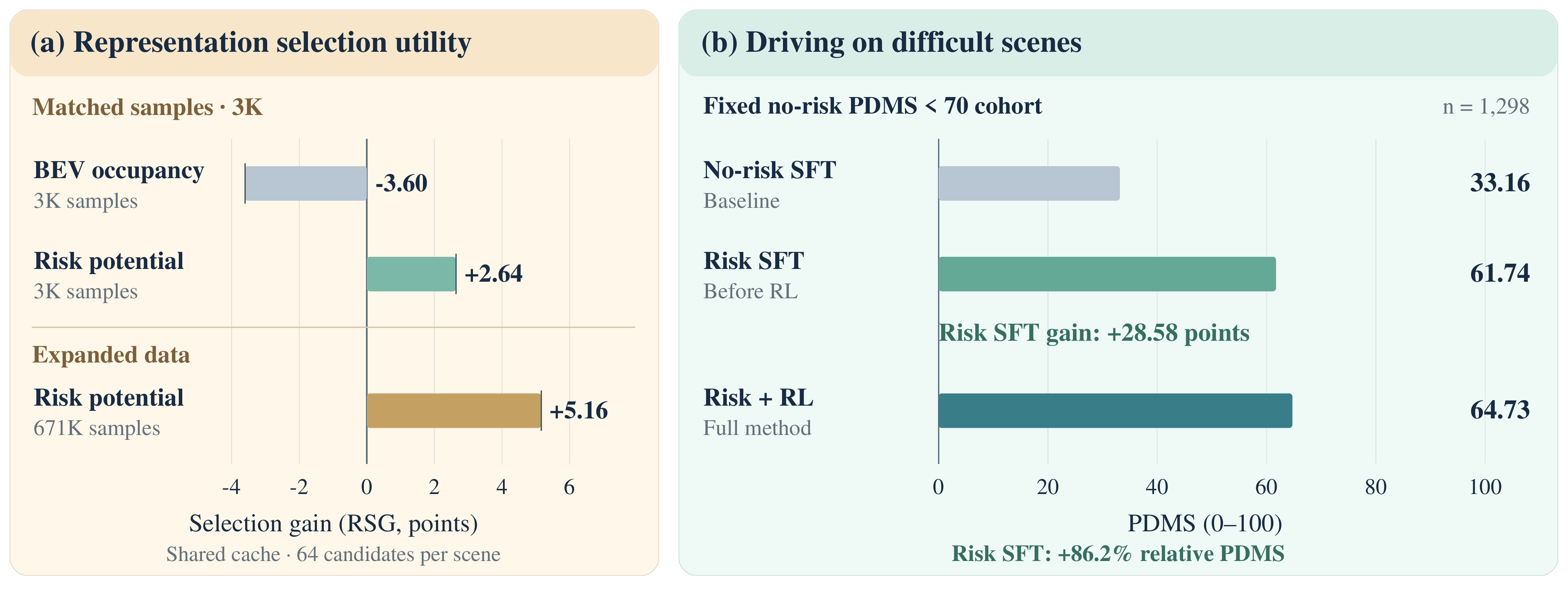}
\end{minipage}\hfill
\begin{minipage}[c]{0.35\linewidth}
\centering\footnotesize
\setlength{\tabcolsep}{1.8pt}
\captionof{table}{Independent readouts on 64 shared candidates per scene. Occ.: BEV occupancy; Risk: risk field. RSG uses the cached composite, separately from PDMS.}
\label{tab:5}
\begin{tabular*}{\linewidth}{@{}l@{\extracolsep{\fill}}rrr@{}}\toprule
Readout & Occ. & Risk & Risk \\
Samples & 3K & 3K & 671K \\\midrule
RLE (m) & 3.096 & 3.039 & 2.475 \\
AP (\%) & 6.88 & 5.31 & 14.74 \\
TRC & -0.039 & -0.016 & 0.112 \\
RSG (pp) & -3.60 & 2.64 & 5.16 \\
\bottomrule\end{tabular*}
\end{minipage}
\caption{Readout selection and difficult-scene performance. (a) RSG on shared candidates: the first two rows use 3K samples; the last uses 671K. (b) Mean PDMS on 1,298 fixed scenes with no-risk SFT PDMS below 70: 33.16, 61.74, and 64.73. The SFT configuration difference is +28.58 points (86.2\% relative); Risk-GRPO adds 2.98. Full-set summaries and cohort increments are in Table~\ref{tab:3}. Only means are shown.}
\label{fig:5}
\end{figure*}

\begin{figure*}[t]
\centering
\newsavebox{\casepanelbox}
\sbox{\casepanelbox}{\includegraphics[width=0.485\linewidth]{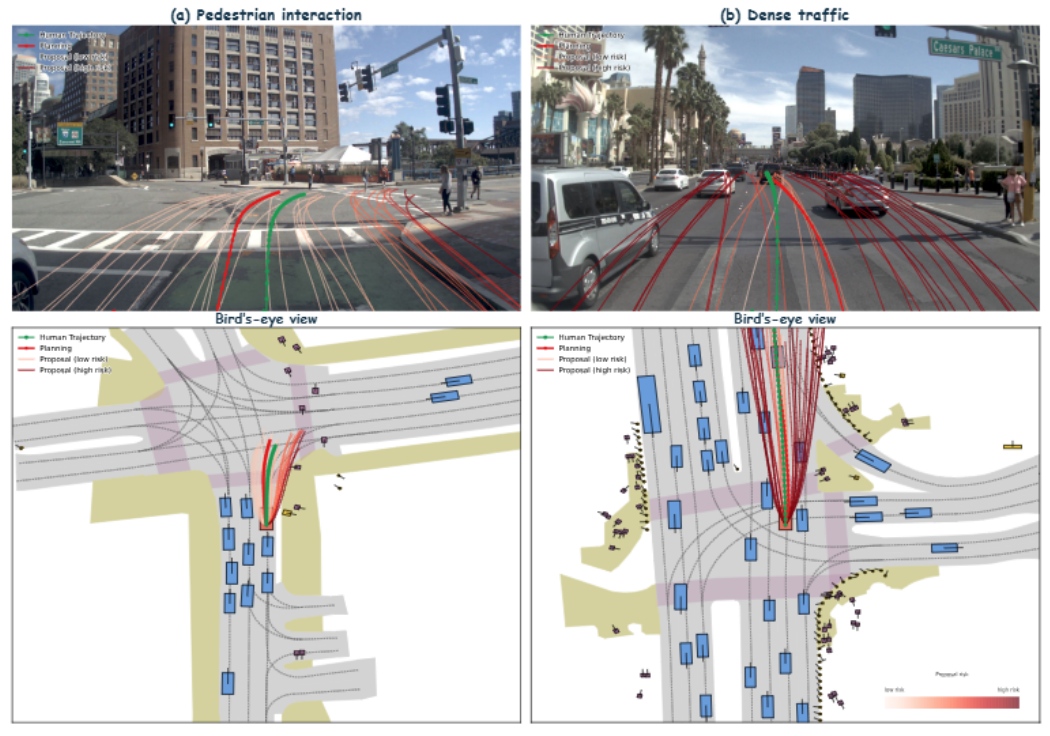}}
\newlength{\casepanelheight}\setlength{\casepanelheight}{\dimexpr\ht\casepanelbox+\dp\casepanelbox\relax}
\begin{subfigure}[t]{0.485\linewidth}
\vspace{0pt}
\centering
\begin{minipage}[t][\casepanelheight][t]{\linewidth}\vspace{0pt}
\includegraphics[width=\linewidth]{figures/fig06_interaction_original.pdf}
\end{minipage}\par
\caption{Interactions and dense traffic}\label{fig:cases-interaction}
\end{subfigure}\hfill
\begin{subfigure}[t]{0.485\linewidth}
\vspace{0pt}
\centering
\begin{minipage}[t][\casepanelheight][t]{\linewidth}\vspace*{8pt}
\includegraphics[width=\linewidth]{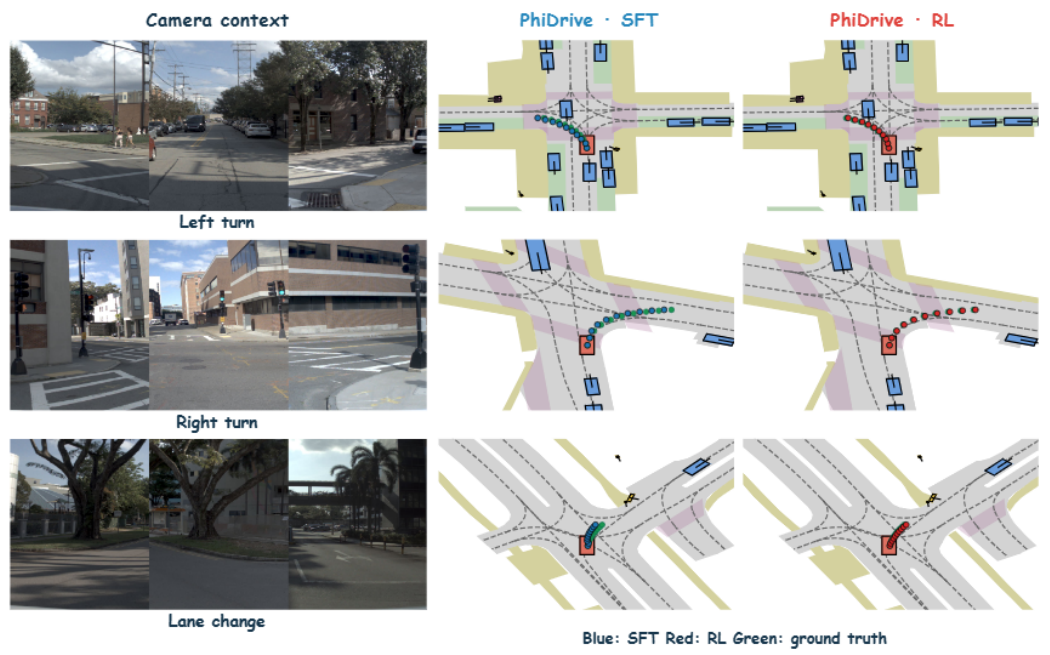}
\end{minipage}\par
\caption{Trajectory comparisons}\label{fig:cases-trajectories}
\end{subfigure}
\caption{Qualitative driving results. (a) Camera, bird's-eye, and risk views show 32 candidates and planned outputs in scenes 4778 and 10800. Red denotes the planned trajectory, green recorded human motion, and field color relative potential. (b) Left turns, right turns, and lane changes compare SFT (blue), Risk-GRPO (red), and recorded human (green) trajectories; local enlargements retain the original scene coordinates.}
\label{fig:6}
\end{figure*}

Potential memory gains 1.14 PDMS and 5.54 points at the 10th percentile, while reducing NC/TTC penalties and low progress (\cref{tab:3}). On the pre-existing 1,319-scene difficult cohort, it adds 4.31 PDMS. The larger change at the 10th percentile highlights improvement in the lower-score region of the scene distribution. Holding source predictions fixed, this comparison supports organizing their combined influence into spatial memory for planning.

\subsection{Driving Quality and Difficult Scenes}
We fix 1,298 scenes where no-risk SFT scores below 70 and evaluate all reported configurations on these same identities (\cref{tab:3}). Risk SFT gains 28.58 PDMS, an 86.2\% relative increase before reward refinement; Risk-GRPO adds 2.98 (\cref{fig:5}b). NC-penalty incidence falls from 35.05\% to 14.95\%, and low progress from 60.94\% to 31.97\%. Risk-GRPO further reduces difficult-cohort low progress to 28.81\%. The substantial gain is already present after risk-conditioned imitation and continues under reward refinement with risk memory fixed.

Across the full set, risk SFT reduces NC-penalty incidence from 5.36\% to 2.50\%, a 53.3\% relative reduction; TTC penalties and low progress also decline. The 10th-percentile PDMS rises from 66.78 to 83.07 and reaches 87.20 after Risk-GRPO. Detailed tail statistics and paired intervals will be provided in a later version.

\subsection{Risk-Potential Field Reconstruction}
We compare the Stage~1 readout on frozen visual memory with the jointly adapted Stage~2 readout and memory, using identical targets and evaluation scenes (\cref{tab:4}). RLE measures center-to-peak distance, footprint-proxy AP ranks field values against ellipse-union masks, and TRC evaluates localization at propagated centers (\cref{fig:4}).

Joint adaptation improves all five metrics: RLE falls from 2.475 to 2.277 meters, and AP rises from 14.74\% to 19.30\%. RLE/AP improve on 66.75\%/72.68\% of their matched valid scenes (details in a later version). Together with MSE, cosine similarity, and TRC, these results show improvements in both spatial localization and the field structure supplied to the planner. They assess the information encoded by field memory: localized source influence and its evolution across propagation slices.

\subsection{Potential-Based Candidate Ranking}
We test the fields' relevance to action quality by ranking the same 64 historical candidates per scene, leaving candidate generation fixed. Ranking uses maximum field exposure; RSG measures the selected candidate's cached score minus the candidate mean (\cref{tab:5}). The 3K readouts share sample counts but differ in capacity and optimization; the cached composite includes DDC (details in a later version).

The 3K risk readout yields +2.64 RSG versus occupancy's $-3.60$, and the 671K risk readout reaches +5.16 (\cref{fig:5}a). Despite lower footprint-proxy AP at 3K, the risk readout ranks trajectories more favorably. Footprint accuracy and selection gain capture complementary properties: spatial object coverage and the relation between path exposure and candidate quality. PhiDrive's flow expert itself generates trajectories directly from visual and field memories.

\subsection{Qualitative Results on NAVSIM}
Figure~\ref{fig:6} presents qualitative driving results on NAVSIM. Camera and bird's-eye views show the road layout, surrounding traffic, and planned trajectories together. In the intersection and dense-traffic cases, candidates colored by field exposure visualize the spatial relationship between risk potentials and alternative motions. The left-turn, right-turn, and lane-change examples compare SFT with Risk-GRPO, showing changes in turning geometry and lateral placement after reward refinement. These examples illustrate the use of traffic context and spatial risk information in trajectory generation.

\section{Conclusion}
We presented PhiDrive, a physics-inspired vision-language-action framework that learns traffic risk potentials before driving actions. Drawing on source--potential--gradient relationships in physical fields, PhiDrive models traffic participants as moving anisotropic sources and constructs a shared spatiotemporal risk-potential field through temporal propagation and multi-source superposition. Joint supervision of potential values, spatial derivatives, and source attributes adapts pretrained visual memory to learn risk representations. The adapted visual memory and explicit temporal field memory jointly condition flow-based planning, while Risk-GRPO further refines the policy through driving rewards. PhiDrive achieves 92.84 PDMS on NAVSIM v1 and 86.29 EPDMS on v2. On the long-tail difficult cohort, risk-conditioned imitation improves mean PDMS by 86.2\% before reward refinement, with further gains from Risk-GRPO. Extensive experiments demonstrate PhiDrive's superior overall driving performance and effectiveness in difficult scenarios. By connecting traffic geometry, risk representation learning, and driving behavior through physics-inspired risk-potential fields, PhiDrive offers a new perspective on addressing challenging and long-tail driving scenarios.

\clearpage
\typeout{PHIDRIVE_MAIN_PAGES=\number\numexpr\value{page}-1\relax}
\section*{LLM Usage Statement}
In this paper, we employ Large Language Models (LLMs)
solely for minor linguistic refinement during the manuscript
preparation stage, such as correcting grammatical errors.
None of the technical content, implementation details, or
experimental results were generated by LLMs.
\end{document}